\documentclass[10pt,twocolumn,letterpaper]{article}

\usepackage[pagenumbers]{cvpr}      %

\newif\ifarxiv %

\usepackage{enumitem}
\usepackage{tabularx}

\usepackage{multirow}
\usepackage{xspace}
\usepackage{colortbl}
\newcommand{\DejaVenu}{\textit{DejaVenu}\xspace}
\newcommand{\DejaZoo}{\textit{DejaZoo}\xspace}
\definecolor{resultgray}{RGB}{240,240,240}

\arxivtrue

\definecolor{cvprblue}{rgb}{0.21,0.49,0.74}
\usepackage[pagebackref,breaklinks,colorlinks,allcolors=cvprblue]{hyperref}

\def\confName{CVPR}
\def\confYear{2027}

\title{\DejaVenu: Metric-Free Dynamic Spatial Memory for Mobile Robots in Changing Environments}
\author{
Juexiao Zhang$^{*}$, Luca Macesanu$^{*}$, Yanheng Zhu, Mohammed K Imam \\[2pt]Yaxi Wang, Greta Perez-Haiek, Prem Sukhadwala \\[2pt]Xinhao Liu, Jing Zhang, Chen Feng \\[5pt]
\small New York University \quad $^{*}$Equal contribution \\[3pt]
\small \url{https://ai4ce.github.io/DejaVenu/}
}

\makeatletter
\apptocmd{\@maketitle}{%
    \begingroup
    \centering
    \includegraphics[width=\textwidth]{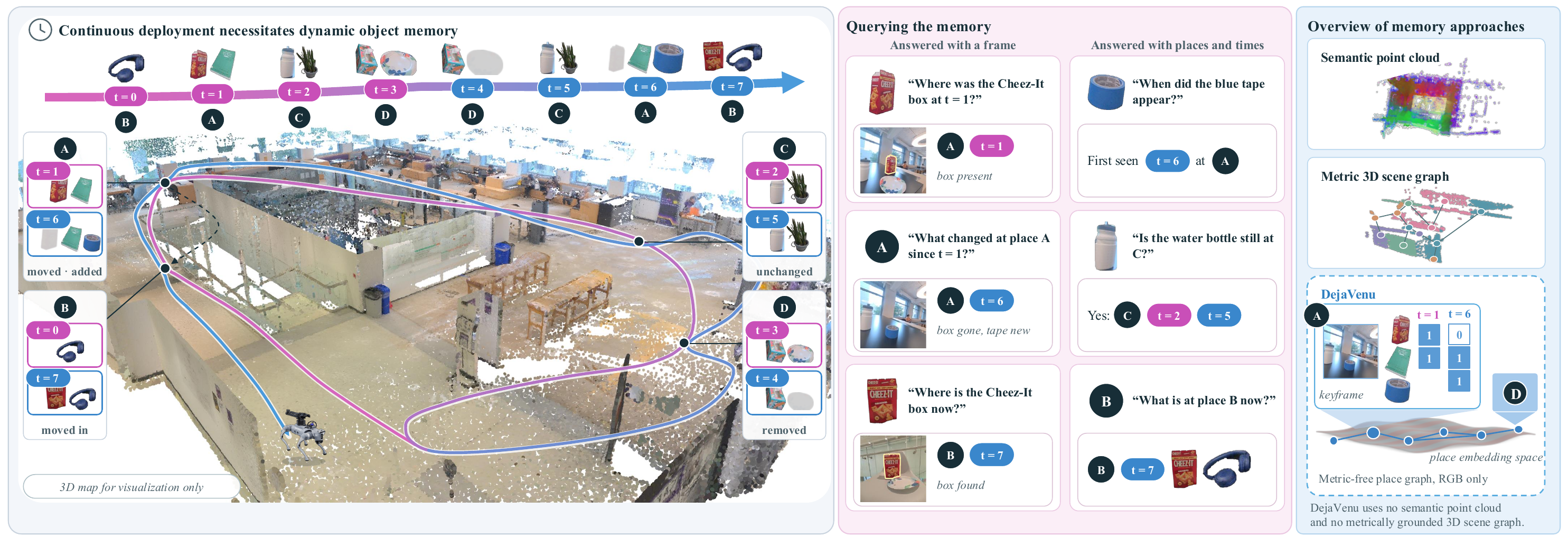}\par
    \captionof{figure}{\textbf{Robot spatial memory in changing environments.} Left:
    during long-term deployment, a robot revisits places A--D while objects are
    moved, added, or removed. Middle: a
    useful memory must tell where an object was, what changed at a place, and
    where an object is now. Right: instead of attaching semantics to geometric
    maps such as semantic point clouds or metric 3D scene graphs, \DejaVenu
    organizes RGB observations in feature space as a metric-free graph of place
    cells, whose objects carry a visit history.}
    \label{fig:teaser}
    \par\vspace{5pt}
    \endgroup
}{}{\PackageError{teaser}{Could not add the teaser to the title block}{}}
\makeatother

\begin{document}
\maketitle
\begin{abstract}
Long-term robot autonomy requires spatial memory that persists over time and
adapts as the environment changes. Most robotic systems build this memory on
dense 3D geometric maps, which are costly to keep semantically up-to-date and
degrade as pose and depth errors accumulate over large scenes and long
deployments. We argue that precise global geometry as spatial memory is no longer a prerequisite:
with today's open-vocabulary perception, vision-language understanding, and
learned navigation policies, a memory carefully organized in feature space can
be an effective format of robot's spatial memory, and an even better one for long-term
deployment in dynamic environments.
We present \DejaVenu, a metric-free dynamic spatial
memory built solely from RGB observations. \DejaVenu incrementally consolidates
visual experiences into a set of semantic place cells that encode places and associated objects
as compact visual-semantic representations. These cells form a graph-structured memory that
supports efficient and localized recall, update, and forgetting
without expensive global re-mapping or dense semantic-geometric integration.
We also introduce \DejaZoo, a real-world benchmark
of 12 scenes traversed repeatedly with scripted object additions, removals, and
relocations. On \DejaZoo, \DejaVenu outperforms eleven geometric and topological
memories in change-aware object state estimation by 14.3 F1 points, 
with the best retrieval accuracy among RGB-only methods. It
also matches memories built from ground-truth depth and pose on GOAT-Bench
and, in real-world navigation, improves three navigation policies on two robots.
\end{abstract}

\section{Introduction}
\label{sec:intro}

Long-term deployment of robots in human environments has been a central
ambition in robotics for decades. Over long horizons, tasks recur, environments
evolve, and objects are moved, removed, and reintroduced by people and other
robots
(\cref{fig:teaser})~\cite{narayana2020lifelong}. A robot in this setting cannot
rely on feedforward policies or short-lived episodic context alone. It needs a
spatial memory that is persistent, searchable, and easy to update as the world
changes.

The common approach is to ground this memory in a dense metric map, built with
SLAM and multi-sensor fusion~\cite{mur2015orb,forster2014svo,sumikura2019openvslam,shan2020lio},
and to attach open-vocabulary semantics to the reconstruction
\cite{jatavallabhula2023conceptfusion,huang2022vlmaps,gu2023conceptgraphs,werby2024hovsg}.
Metric maps provide geometric structure, but their quality depends on the
accuracy of pose and depth estimation.
Over large scenes and long deployments, odometry drift and
estimation errors accumulate and corrupt the semantics layered on top.
Maintaining dense semantic features is also expensive as environments grow and change
\cite{huang2022visual}. Some recent approaches propose volumetric rendering or Gaussian splatting
as an alternative to dense semantic mapping by distilling open-vocabulary visual and language features
into the radiance fields or Gaussian blobs~\cite{kerr2023lerf,zou2025m3}. 
However, such representations are still sensitive to
camera pose estimations and are typically optimized per scene and hard to update when scene changes~\cite{wang2024open}.
These inherent limitations motivate alternative spatial memory that is more flexible, scalable and
continuously updatable than dense metric maps.

Humans, in contrast, build persistent and readily revisable spatial memories
from visual experience, without precise metric
reconstruction~\cite{o1979precis}. People remember places and the objects in
them over long time spans, and update this memory quickly when something changes.
This suggests a different design point for robot memory: compact, extensible,
and place-centric, with little geometry, yet still queryable and navigable.
Traditionally, robots relied on geometric maps to retrieve objects, plan, and navigate.
Today, open-vocabulary perception~\cite{ravi2024sam,zhai2023sigmoid},
vision-language understanding~\cite{team2023gemini}, and learned visual
navigation policies~\cite{sridhar2024nomad,cheng2024navila} take over much of
this role,  make it possible to free the memory from precise geometry estimation.

Motivated by this perspective, we present \DejaVenu (French \emph{d\'ej\`a venu},
``already been here''), a \emph{metric-free}
dynamic spatial memory for mobile robots in changing environments. \DejaVenu
takes only RGB observations and organizes them in feature space as a graph of
\emph{place cells}. Each cell consolidates repeated observations of a place and
its objects into compact embeddings, and edges encode topological adjacency
instead of metric coordinates. Each object keeps a \emph{visit history} of
whether it was seen on each visit, so the memory can distinguish objects that
are present, removed, or never observed. When the scene changes, \DejaVenu updates only the
revisited cells instead of re-mapping a global reconstruction. Because place
assignment, loop closure, and object association all operate in compact feature space,
the memory is flexible to change, robust over large scenes and long
deployments, and free of geometric error accumulation. The resulting graph
supports open-vocabulary object queries
and provides visual waypoints for navigation.

To evaluate memory under change in a controlled setting, we introduce \DejaZoo,
a real-world benchmark of 12 indoor and outdoor scenes of 165--950\,$\mathrm{m}^2$,
traversed repeatedly, three times for each test scene, with scripted and annotated object
additions, removals, and relocations. On \DejaZoo,
\DejaVenu outperforms eleven geometric and topological memories in classifying
object states as present, removed, or never observed, with a margin of 14.3 
in F1, and achieves the best retrieval accuracy among RGB-only methods.
On GOAT-Bench~\cite{khanna2024goat}, where an LLM agent plans over the scene memory, \DejaVenu serves
as a drop-in memory and matches memories built from ground-truth depth and pose.
On two real robots, \DejaVenu works with and benefits three representative navigation
policies: an image-goal policy~\cite{sridhar2024nomad}, a geometry-based image-goal navigator~\cite{garg2026mast3r}, and a recent 
vision-and-language navigation model~\cite{wang2026lightnav}.

\noindent In summary, our contributions are:
\begin{itemize}[leftmargin=*,itemsep=1pt,topsep=2pt]
\item \DejaVenu, a metric-free, place-centric spatial memory that supports
persistent recall, open-vocabulary queries, change-aware object states, and localized
updates from RGB observations alone.
\item \DejaZoo, a real-world multi-traversal benchmark with scripted object
changes and object grounding annotations for evaluating spatial memory under change.
\item Experiments on \DejaZoo, GOAT-Bench, and two robot platforms showing that our metric-free, 
feature-space memory outperforms geometric memory in changing environments,
matches it in static ones, and benefits various navigation policies as their
memory.
\end{itemize}

\section{Related Work}
\label{sec:related}

\noindent\textbf{Dense metric mapping.}
Dense maps are built with visual, visual-inertial, and LiDAR SLAM~\cite{mur2015orb,forster2014svo,sumikura2019openvslam,qin2018vins,lipson2024deep,shan2018lego,shan2020lio,xu2022fast,zheng2024fast,chen2023deepmapping2,guadagnino2025kiss,labbe2019rtab}, and feed-forward models now recover strong geometry from RGB alone~\cite{wang2024dust3r,leroy2024grounding,murai2025mast3r,zhou2025mast3r,wang2025vggt,lin2025depth}, scaling to long inputs through submapping~\cite{maggio2026vggtslam2,deng2025vggt} or long-context streaming~\cite{zhang2026loger,chen2026lingbot,han2026abot}.
Over long, multi-session streams, residual drift remains, and any semantics layered on top inherit it.
We evaluate several of these methods as baselines with the same semantic front end as \DejaVenu, which does not attempt global reconstruction.

\begin{figure*}[!t]
    \centering
    \includegraphics[width=0.98\textwidth]{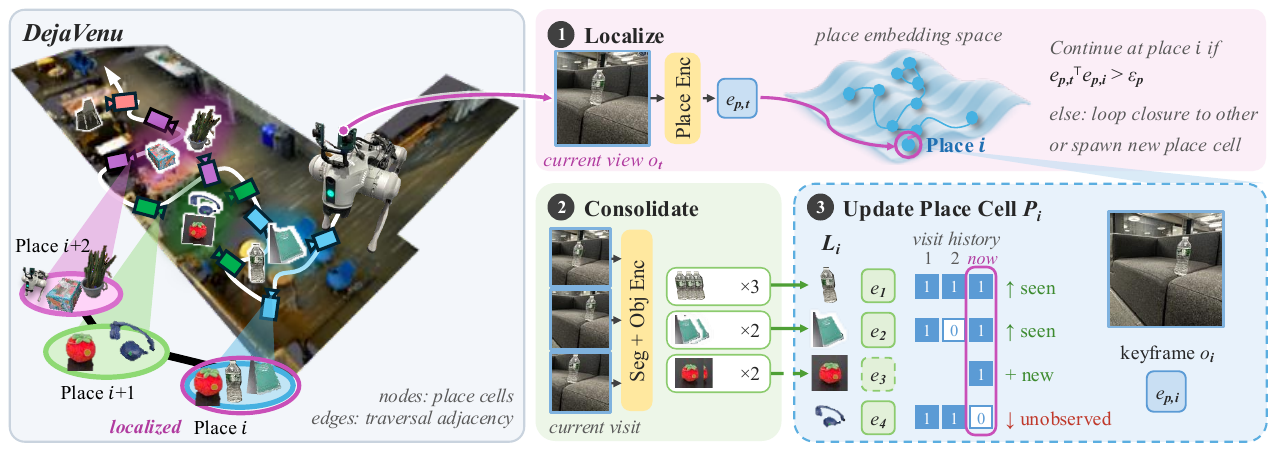}
    \caption{\textbf{\DejaVenu overview.} Place cells (nodes) are linked by
    traversal adjacency (edges).
    (1)~Localize: the current view's place embedding is matched to a stored cell,
    or triggers a loop closure or a new cell. (2)~Consolidate: objects observed
    during the visit are merged into the visited cell's object list.
    (3)~Update: each object appends a visit-history bit, 1 if seen and 0 if
    unobserved.}
    \label{fig:method}
\end{figure*}

\noindent\textbf{Graph-based scene representations.}
3D scene graphs~\cite{krishna2016visual,armeni20193d,hughes2022hydra,gu2023conceptgraphs,werby2024hovsg,yang2024snapmem} offer a compact abstraction but are usually built on meshes, point clouds, or voxels, and thus rely on RGB-D sensing and SLAM like dense maps.
Metric-free graphs instead connect places or landmarks for navigation~\cite{savinov2018semi,kim2023tsgm}, link image segments for open-vocabulary planning, as in RoboHop~\cite{garg2024robohop}, or learn place--object association from unposed RGB with supervised training, as in MSG~\cite{zhang2024multiview}.
They model static connectivity and do not record how the contents of a place change.
\DejaVenu keeps this metric-free format with off-the-shelf features and adds temporal object evidence to each place, and learned local policies~\cite{sridhar2024nomad,garg2026mast3r,wang2026lightnav} can follow its waypoints without a global map.

\noindent\textbf{Semantic and dynamic memory for robots.}
Open-vocabulary memories lift vision-language features into point clouds, voxels, or object databases~\cite{shafiullah2022clip,liu2024ok,liu2025dynamem}, or into neural fields and Gaussian splats~\cite{kerr2023lerf,zou2025m3}, queried by text embeddings or language models~\cite{yang2024llm_grounder}; errors in pose and depth thus directly corrupt grounding.
For change, DynaMem~\cite{liu2025dynamem} ray-casts through a voxel map, LT-Mem~\cite{lee2026ltmem} aligns per-session reconstructions, and SuperMap~\cite{zhao2026supermap} maintains a spatio-temporal object map on SLAM. All rely on geometry to decide whether an object should have been visible, whereas \DejaVenu detects change in feature space.

\section{\DejaVenu: Metric-Free, Place-Centric Dynamic Spatial Memory}
\label{sec:method}
\noindent\textbf{Problem setup.}
We consider a robot that receives a stream of RGB observations from one or more
onboard cameras, without pose or depth, over multiple traversals of a changing
environment. We regard its spatial memory as competent if, at any time, it can
answer three types of query:
(i) \emph{object retrieval}: given a text query, return a frame that shows the object
at its latest location;
(ii) \emph{object state}: classify the queried object as
\textbf{A}~never observed, \textbf{B}~currently present, together with where it
is, or \textbf{C}~previously observed but now absent; and
(iii) \emph{navigation}: plan a path through the memory from the robot's
current place to a queried goal, expressed as a sequence of visual waypoints.
The object retrieval and the three states cover object appearance, disappearance, and relocation.
Together, these queries capture the essential mission of a robot spatial memory
in a dynamic environment: track how objects change over time and know how to
reach them.

\noindent\textbf{Overview.}
\DejaVenu maintains a graph whose nodes are \emph{place cells} in visual feature
space (\cref{fig:method}). Incoming frames are localized against this graph
(\cref{sec:place}), object observations are consolidated into the cell being
visited
(\cref{sec:object}), and each visit updates the objects' visit histories
(\cref{sec:visit}). All three query types are answered from the same \DejaVenu graph (\cref{sec:query}).

\subsection{Place Cells and Graph Construction}
\label{sec:place}
A place cell $P_i=(\mathbf{e}_{p,i},L_i)$ stores a keyframe place embedding
$\mathbf{e}_{p,i}$ and an object list $L_i$ holding object embeddings and their
visit history (\cref{fig:method}).
At each step, the images
from all onboard cameras are encoded with a visual place recognition encoder 
into the current place embedding $\mathbf{e}_{p,t}$. 
If there are more than one onboard cameras, their embeddings are concatenated in a fixed order.
We call the
cell the robot is currently localized to the \emph{visited cell}. While
$\mathbf{e}_{p,t}$ stays above a place threshold $\varepsilon_p$ in cosine
similarity to the visited cell,
the observation is assigned to that cell. When similarity drops
below $\varepsilon_p$, \DejaVenu searches all stored cells for a loop closure.
If no stored cell matches, it creates a new cell with $\mathbf{e}_{p,t}$ as its
keyframe embedding
and connects it to the previously visited cell. Spatial adjacency is therefore
encoded by graph edges rather than by metric distance.

\subsection{Object Consolidation}
\label{sec:object}
In each visit to place cell $i$, object segment embeddings are buffered.
When the robot leaves the cell, buffered observations are grouped greedily:
each unassigned observation becomes a group anchor, and later unassigned
observations whose cosine similarity to that anchor is at least
$\varepsilon_o$ join its group. Each group descriptor is the normalized mean
of its members. These group descriptors are then matched to the existing
object bank. Each group selects its most similar eligible bank entry with
similarity at least $\varepsilon_o$, and each bank entry is matched at most
once in this update. A matched entry is updated by
\begin{equation}
\mathbf{e}_l \leftarrow
\frac{\mathbf{e}_l+\mathbf{e}_b}
{\|\mathbf{e}_l+\mathbf{e}_b\|_2},
\qquad
\mathbf{e}_b^\top\mathbf{e}_l\geq\varepsilon_o.
\label{eq:consolidation}
\end{equation}
Unmatched groups become new entries. This is recursive averaging across
visits; it does not weight updates by the number of historical observations.
Each entry also keeps its \emph{sightings}, \ie, links to the source frame and
timestamp of every merged observation. A retrieved object can therefore trace to
a frame that actually shows it, even when the cell's keyframe was captured at
another time.

\subsection{Managing Visit History}
\label{sec:visit}
A \emph{visit} is a maximal contiguous interval assigned to one cell. When a
visit ends, every object entry in that cell receives one bit: $1$ if the entry
received a sighting during the visit and $0$ otherwise. These bits form the
entry's \emph{visit history}, which begins at its first sighting and lets
\DejaVenu track changes over time.

Change detection in \DejaVenu is local and stays in feature space. A missed
detection is informative only if the robot is known to be in the place where
the object was seen. Geometric maps establish this through visibility reasoning
in a metric frame. \DejaVenu establishes it by place-embedding matching, and
decides whether an object was seen by object-embedding matching, so neither step
involves geometry.
Three properties follow. First, updates are \emph{local}: only the
revisited cell changes, and no global map is re-optimized. Second, errors stay
contained: cells that are not revisited are never updated, and even a wrong
place match affects only one cell instead of propagating through a global map.
Third, a $0$ bit lowers the evidence for current
presence but keeps the embedding and its sightings, so the memory still knows
that the object was present before. Entries with a long run of $0$ bits can be
pruned to bound memory size.
If a place changes so much that it is no longer recognized, a new cell is
created. The old cell then receives few or no visits and naturally becomes
obsolete.

\subsection{Querying and Navigation}
\label{sec:query}
\noindent\textbf{Retrieval.}
A text query is encoded as $\mathbf{e}_q$, and every object entry $c$ in the
graph is scored by $s(c)=\mathbf{e}_q^\top\mathbf{e}_c$. The highest-scoring
entries are returned together with the frame of their latest sighting, which
shows where each object was last seen.

\noindent\textbf{Object state.}
For an object state query, \DejaVenu first checks whether the object has ever
been observed. If no entry scores above a similarity threshold $\tau$, it
answers \textbf{A}---never observed. Otherwise, it takes the more recently
observed among the highest-scoring entries and reads the latest bit of its
visit history. A $1$ means the object was seen on the last visit to its place,
giving \textbf{B}---currently present at that place---and the retrieved frame
is returned. A $0$ means the object was missed, producing the answer \textbf{C}---previously
observed but now absent.

\noindent\textbf{Contextual queries.}
Additionally, grouping objects in place cells allows simple relational queries such as ``the tissue
box next to the bench'' without the object relation labels used in scene
graphs. When queried, the best-matching entries are reranked with the other
objects in their cell:
\begin{equation}
s_{\mathrm{ctx}}(c)=s(c)+
\operatorname{avg}_{c'\in L_i\setminus\{c\}}s(c'),
\end{equation}
where $c$ is the queried object and $c'$ are its contextual neighbors that belong to cell $P_i$.
Some visualization of the contextual queries is in~\cref{fig:context}.

\noindent\textbf{Navigation.}
The robot localizes its start cell by matching its current observation with the place keyframe embeddings. The goal comes
from object retrieval, which returns both the goal object's frame and the cell
where it was seen.
A shortest-path search with edge cost
$d_{ij}=1-\mathbf{e}_{p,i}^{\top}\mathbf{e}_{p,j}$ connects the two cells. The
keyframes along the path, followed by the retrieved object frame, are passed as image subgoals to a local navigation policy
(\cref{fig:navigation-pipeline}).

\section{The \DejaZoo Benchmark}
\label{sec:benchmark}

\begin{figure*}[!t]
    \centering
    \includegraphics[width=0.86\textwidth]{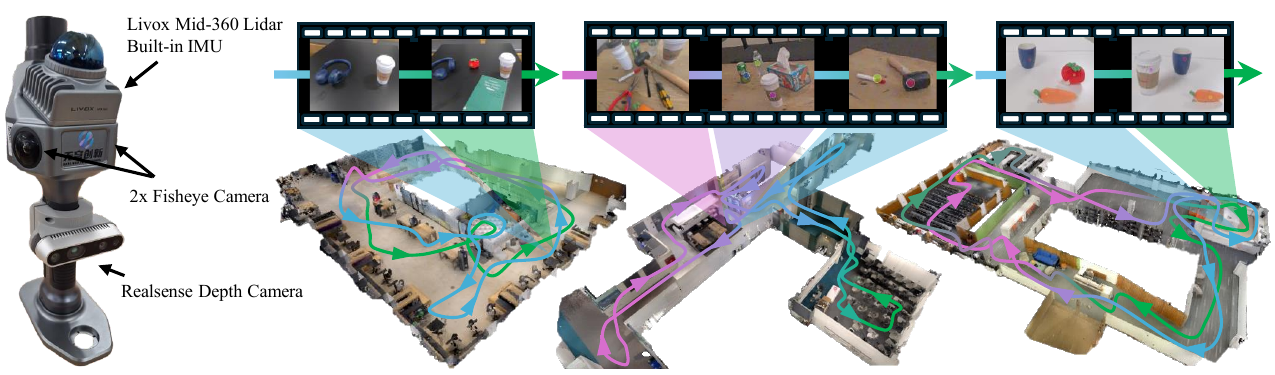}
    \caption{\textbf{\DejaZoo.} Left: capture rig; \DejaVenu uses only the
    fisheye RGB images. Right: example scenes traversed three times with objects
    added, removed, or relocated in between.}
    \label{fig:environments}
\end{figure*}

Most embodied memory benchmarks assume static scenes: objects stay where they
were first seen, so a memory that never forgets is rarely penalized.
\DejaZoo instead evaluates memory under controlled change.

\noindent\textbf{Design.}
\DejaZoo contains 12 large indoor and outdoor scenes ranging
from 165\,$\mathrm{m}^2$ to 950\,$\mathrm{m}^2$. Every test scene is captured in three traversals with a MetaCam
Air scanner, which carries factory-calibrated LiDAR and dual fisheye cameras as illustrated in~\cref{fig:environments}.
Between traversals, objects are added, removed, or relocated to simulate the
changes a robot encounters during long-term deployment. The arrangements are
generated by a randomization script that ensures every scene contains all three
kinds of change.
The scanner's LiDAR-inertial-visual pipeline produces
camera poses and a dense 3D map of each scene~\cite{liu2025wanderland}, and
annotators label objects directly in the images, yielding around 8,000
annotations over more than 50 unique objects. Poses, maps, and annotations serve
as evaluation ground truth.

\noindent\textbf{Continuous deployment.}
Importantly, each method receives the three traversals of a scene as one continuous video
without knowing the traversal boundaries, as a robot deployed in a changing environment
would. We query the memory at the end of each traversal and accumulate the
results over all three. For example, if an object appears in traversal~1 and is
relocated in traversal~2, the correct retrieval at the end of traversal~2 is its
new location. If it instead disappears in traversal~2, retrieval should return
its last appearance in traversal~1, and its state should be \textbf{C}.

\noindent\textbf{Tasks and evaluation metrics.}
We separate 3 scenes as validation split for selecting hyperparameters.
The remaining 9 scenes form the test split, on which all results and
method ablations are reported. We evaluate the two memory tasks defined in
\cref{sec:method}.
For \emph{object retrieval}, the test split contains 198 queries. A prediction
is correct if the returned frame shows the queried object at its latest
location. As with Recall@$k$, we report two levels of tolerance. Top-1 scores
the latest sighting of the highest-ranked candidate. Top-2 Recent allows one
extra candidate but still returns a single frame, the more recently observed of
the top two.
For \emph{object state}, the test split contains 270 queries: 32 never observed,
198 present, and 40 removed.
To de-bias the imbalanced classes, we report per-class F1 and Macro-F1, the
unweighted mean over the three classes.

\section{Experiments}
\label{sec:experiments}

Our experiments test the central claim of this paper: a memory organized in
feature space, without precise global geometry, is an effective robot spatial
memory and is better suited to changing environments. We first compare
\DejaVenu with geometric and topological memories on \DejaZoo
(\cref{sec:exp-dynamic}) and ablate its key design elements
(\cref{sec:exp-ablation}). We then show that it transfers beyond our benchmark:
on GOAT-Bench it serves as a drop-in memory for an MLLM agent
(\cref{sec:exp-static}), and on two real robots it improves three navigation
policies (\cref{sec:exp-robot}).

\subsection{Setup}
\label{sec:exp-setup}
\noindent\textbf{Implementation.}
We use SALAD~\cite{Izquierdo_CVPR_2024_SALAD} place features with
$\varepsilon_p{=}0.7$ and $\varepsilon_o{=}0.8$, selected on the validation
split (\cref{sec:exp-ablation}). Text
queries are encoded with SigLIP and queried with threshold 
$\tau{=}0.14$ for all methods.

\noindent\textbf{Baselines.}
We compare against eleven methods in two families (\cref{tab:localization}).
All methods, including \DejaVenu, share the same semantic front end: objects are
segmented with SAM~2~\cite{ravi2024sam} and encoded with
SigLIP~\cite{zhai2023sigmoid}. Differences in results therefore come from
memory design, not perception. The dense metric maps comprise six recent RGB
reconstruction methods and LIV-SLAM Semantic Map, which directly uses the
scanner's LiDAR-inertial-visual point cloud. Following
DynaMem~\cite{liu2025dynamem}, each dense map is lifted to semantic voxels.
Except for LT-Mem, which uses its own multi-session update, the voxel maps are
updated with DynaMem's ray-casting visibility carving, which removes objects
whose voxels are observed as free space on a later observation. Each voxel
aggregates projected embeddings from specific RGB observations, so a retrieved
voxel traces back to its source frames and all methods are scored with the same
frame-retrieval metric. The topological baselines are object-graph and
segment-graph memories. All methods process each scene as one continuous
stream, with two exceptions: LT-Mem receives ground-truth traversal boundaries,
following its multi-session protocol, and LIV-SLAM Semantic Map inherits them
from the scanner reconstruction. 
Not all baselines natively differentiate between removed objects and never-observed ones. 
For the dense voxel maps, ConceptGraphs, and HOV-SG, 
we keep their removed voxels and objects as separate historical evidence so that they can answer object state C; 
RoboHop has no removal mechanism and answers only A or B, and 
SuperMap uses its native object lifecycle. 
We will cover more details in the supplementary material.

\begin{table*}[!t]
\centering
\caption{\textbf{Object retrieval and object state query performance on the \DejaZoo test split (\%).}
All methods share the same SAM~2 and SigLIP front end. Retrieval: exact-frame
accuracy. Object state: F1 for never observed (A), present (B), and removed (C).
Session ID: ground-truth traversal boundaries are given. Shading: top three performances per
column, darker for higher ranks.}
\label{tab:localization}
\small
\setlength{\tabcolsep}{3pt}
\begin{tabular*}{\textwidth}{@{\extracolsep{\fill}}lcccccccccc@{}}
\toprule
 & \multicolumn{4}{c}{\textbf{Input}} & \multicolumn{2}{c}{\textbf{Retrieval}} & \multicolumn{4}{c}{\textbf{Object State}} \\
\cmidrule(lr){2-5}\cmidrule(lr){6-7}\cmidrule(l){8-11}
\textbf{Method} & \textbf{RGB} & \textbf{Depth} & \textbf{IMU} & \textbf{Session ID} &
\textbf{Top-1} & \textbf{Top-2 Recent} & \textbf{A-F1} & \textbf{B-F1} & \textbf{C-F1} & \textbf{Macro-F1} \\
\midrule
\multicolumn{11}{l}{\textbf{\textit{Dense Metric Map}}} \\
VGGT-SLAM2~\cite{maggio2026vggtslam2} & $\checkmark$ &  &  &  & 34.9 & 34.9 & 41.74 & 29.54 & 27.66 & 32.98 \\
LoGeR~\cite{zhang2026loger} & $\checkmark$ &  &  &  & 47.5 & 48.0 & \cellcolor{blue!9}72.97 & 35.48 & 28.44 & 45.63 \\
LT-Mem~\cite{lee2026ltmem} & $\checkmark$ &  &  & $\checkmark$ & 53.5 & 51.5 & 45.05 & 80.00 & \cellcolor{blue!18}50.85 & \cellcolor{blue!9}58.63 \\
LingBot-Map~\cite{chen2026lingbot} & $\checkmark$ &  &  &  & 60.6 & 58.1 & 65.62 & 45.88 & 28.43 & 46.64 \\
ABot-Recon~\cite{han2026abot} & $\checkmark$ &  &  &  & 61.6 & 64.7 & 70.00 & 75.34 & 23.42 & 56.25 \\
DepthAnything3~\cite{lin2025depth} & $\checkmark$ &  &  &  & 67.2 & 67.2 & \cellcolor{blue!18}73.53 & 67.71 & 37.91 & \cellcolor{blue!18}59.72 \\
LIV-SLAM Semantic Map & $\checkmark$ & $\checkmark$ & $\checkmark$ & $\checkmark$ & \cellcolor{blue!28}75.3 & \cellcolor{blue!18}80.8 & 57.14 & 49.30 & 25.00 & 43.81 \\
\midrule
\multicolumn{11}{l}{\textbf{\textit{Topological Graph}}} \\
ConceptGraphs~\cite{gu2023conceptgraphs} & $\checkmark$ & $\checkmark$ &  &  & 54.0 & 56.1 & 42.65 & 54.48 & \cellcolor{blue!9}38.40 & 45.18 \\
HOV-SG~\cite{werby2024hovsg} & $\checkmark$ & $\checkmark$ &  &  & 60.1 & 67.2 & 52.10 & 75.07 & 18.75 & 48.64 \\
RoboHop~\cite{garg2024robohop} & $\checkmark$ &  &  &  & 65.7 & 76.8 & 64.29 & \cellcolor{blue!18}86.49 & 0.00 & 50.26 \\
SuperMap~\cite{zhao2026supermap} & $\checkmark$ & $\checkmark$ & $\checkmark$ &  & \cellcolor{blue!9}67.7 & \cellcolor{blue!9}79.8 & 61.02 & \cellcolor{blue!28}86.62 & 0.00 & 49.21 \\
\DejaVenu (Ours) & $\checkmark$ &  &  &  & \cellcolor{blue!18}70.7 & \cellcolor{blue!28}81.8 & \cellcolor{blue!28}78.26 & \cellcolor{blue!9}86.46 & \cellcolor{blue!28}57.47 & \cellcolor{blue!28}74.06 \\
\bottomrule
\end{tabular*}
\end{table*}

\begin{figure}[!t]
    \centering
    \includegraphics[width=\linewidth]{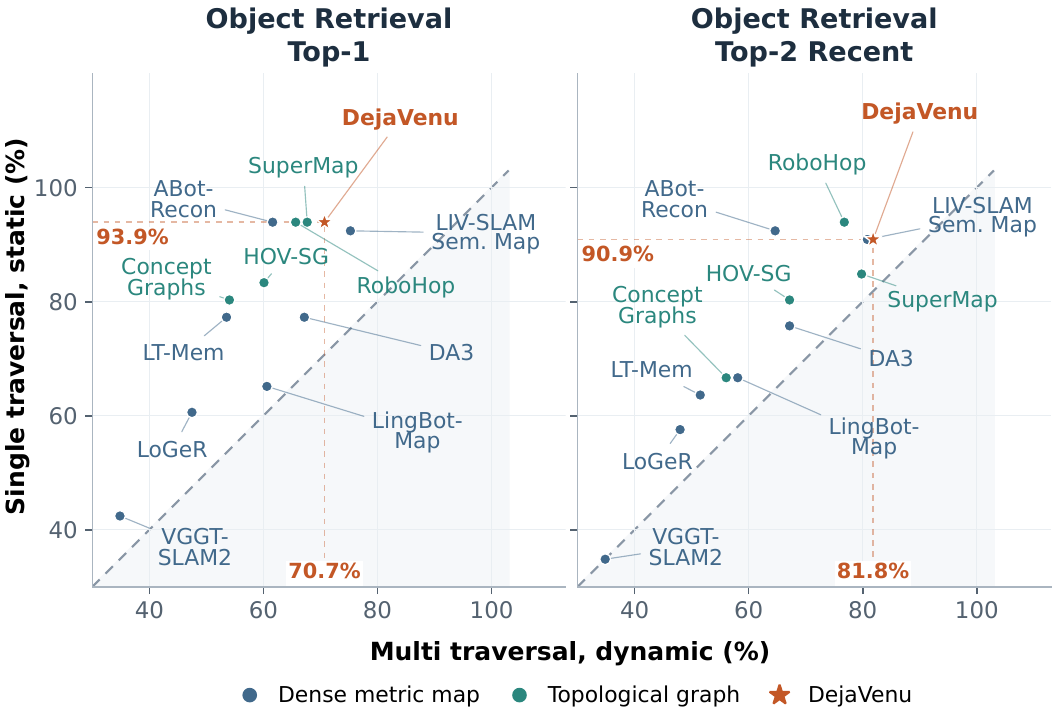}
    \caption{\textbf{Retrieval degrades under change.} Accuracy on the
    first traversal (i.e., a static scene) versus all three traversals (dynamic). Points above
    the diagonal lose accuracy.}
    \label{fig:retrieval-static-dynamic}
\end{figure}

\begin{figure}[!t]
    \centering
    \includegraphics[width=\linewidth]{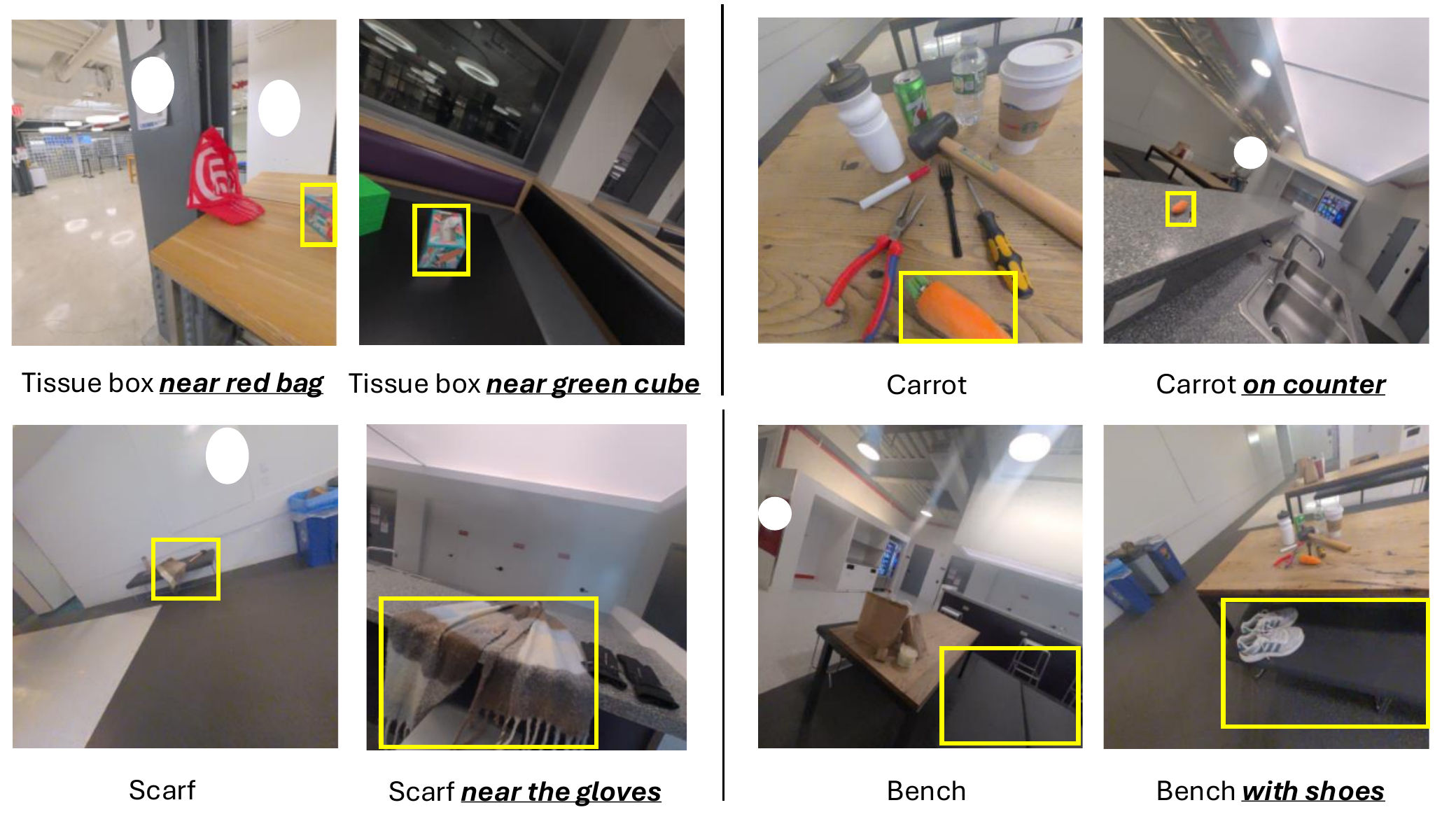}
    \caption{\textbf{Contextual retrieval.} Frames retrieved for plain
    and contextual (bold) queries.}
    \label{fig:context}
\end{figure}

\subsection{Memory Under Change}
\label{sec:exp-dynamic}

\noindent\textbf{\DejaVenu performs best under change.}
\DejaVenu reaches 74.06 Macro-F1, 14.3 points above the strongest baseline, 
and is first or within 0.2 points of first on every
class (\cref{tab:localization}). The largest margin is on removed objects (C),
the class that requires tracking scene change. For retrieval, it achieves top
performance using only RGB, only slightly lower than the privileged LIV-SLAM Map.
SuperMap also shows strong retrieval results.

\noindent\textbf{Dynamic scenes are challenging, especially for geometric memories.}
\cref{fig:retrieval-static-dynamic} compares retrieval on the first traversal,
a static scene, with retrieval over all three traversals. On the first
traversal, the strongest methods cluster within a few points of each other,
about 90--94\% Top-1. Once objects move and observations grow, every method
loses accuracy and the spread widens to more than 40 points, while \DejaVenu
stays at the top. Geometry and privileged information do not close this gap:
LIV-SLAM Semantic Map fuses RGB, depth, and IMU and knows the traversal
boundaries, yet reaches only 25.00 C-F1; LT-Mem also receives the boundaries
and trails \DejaVenu on C (50.85 versus 57.47); and the other dense maps stay
between 23 and 38 C-F1. Accurate geometry helps locate objects within a single
traversal, but removal detection through visibility tests degrades as revisits
and estimation errors accumulate.

\noindent\textbf{Place-centric organization makes change observable.}
RoboHop and SuperMap match \DejaVenu on present objects (B-F1 of 86.49 and 86.62
versus 86.46) but score 0 on C, even though SuperMap uses depth and IMU.
RoboHop links image segments without a notion of revisiting a place, so it can
only record that an object was seen. SuperMap archives an object only after
repeated disappearance votes, and an object that is still active answers B even
after it has moved, so removals do not surface as C in our streams. Because
\DejaVenu organizes objects by place, each revisit is a natural point to check
which of a place's objects are still there, and its visit history turns these
checks into evidence of removal.

\noindent\textbf{Contextual queries.}
Place-centric organization also brings a side benefit. Just as a word's meaning
is shaped by its context~\cite{mikolov2013word2vec}, an object is better
identified by the objects that share its place. Co-located objects therefore
distinguish otherwise identical category queries (\cref{fig:context}), without
relation labels or object-level supervision.

\begin{table}[!t]
\centering
\footnotesize
\setlength{\tabcolsep}{2pt}
\renewcommand{\arraystretch}{1.08}
\caption{\textbf{Consolidation and place assignment} on the \DejaZoo
test split (\%). \#Obj.: object entries per scene. \emph{Visit-end only} merges object
observations only when a visit ends. \emph{GT pose} replaces visual place
assignment with cells defined by ground-truth poses within the given translation
and rotation tolerance.}
\label{tab:consolidation-pose-ablation}
\begin{tabularx}{\columnwidth}{@{}l*{5}{>{\raggedleft\arraybackslash}X}@{}}
\toprule
 & & \multicolumn{2}{c}{Retrieval (\%)} & \multicolumn{2}{c}{State F1 (\%)} \\
\cmidrule(lr){3-4}\cmidrule(l){5-6}
Variant & \#Obj. & Top-1 & Top-2 & C & Macro \\
\midrule
\rowcolor{resultgray}
\textbf{Full \DejaVenu} & 3.04k & 70.71 & 81.82 & 57.47 & 74.06 \\
No consolidation & 13.07k & 65.66 & 76.77 & 41.18 & 59.48 \\
Visit-end only & 8.30k & 67.17 & 83.84 & 53.85 & 68.63 \\
\midrule
GT pose, $0.5$\,m \& $45^\circ$ & 2.45k & 70.20 & 81.31 & 56.00 & 71.03 \\
GT pose, $1$\,m \& $45^\circ$ & 1.85k & 73.23 & 81.82 & 60.61 & 70.73 \\
GT pose, $2$\,m \& $90^\circ$ & 1.18k & 76.77 & 86.36 & 66.67 & 72.77 \\
\bottomrule
\end{tabularx}
\par\vspace{7pt}
\caption{\textbf{Visit history} on the \DejaZoo test split (\%).
\emph{Full \DejaVenu} records an absent only when the robot revisits the entry's
place. \emph{No visit history} keeps all sightings. \emph{Time decay} marks an
entry absent after 100 observations without a sighting, wherever the robot is.}
\label{tab:memory-update-ablation}
\begin{tabularx}{\columnwidth}{@{}l*{4}{>{\raggedleft\arraybackslash}X}@{}}
\toprule
Update rule & A-F1 & B-F1 & C-F1 & Macro-F1 \\
\midrule
\rowcolor{resultgray}
\textbf{Full \DejaVenu} & 78.26 & 86.46 & 57.47 & 74.06 \\
No visit history & 78.26 & 87.24 & 0.00 & 55.17 \\
Time decay & 78.26 & 66.01 & 44.85 & 63.04 \\
\bottomrule
\end{tabularx}
\end{table}

\begin{figure}[!t]
    \centering
    \begin{subfigure}[t]{0.49\linewidth}
        \centering
        \includegraphics[width=\linewidth]{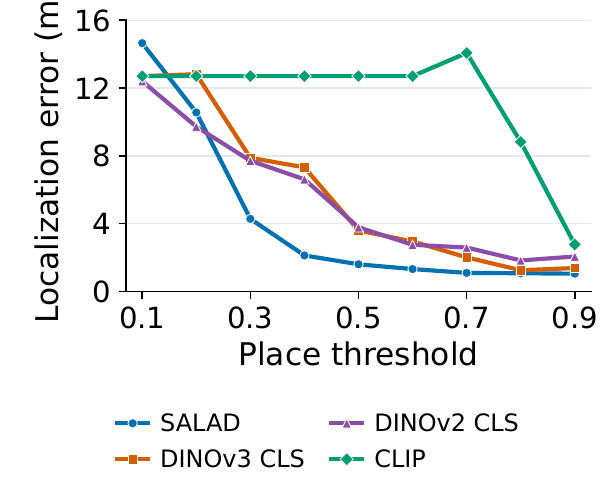}
        \caption{Localization error}
        \label{fig:place-localization-error}
    \end{subfigure}\hfill
    \begin{subfigure}[t]{0.49\linewidth}
        \centering
        \includegraphics[width=\linewidth]{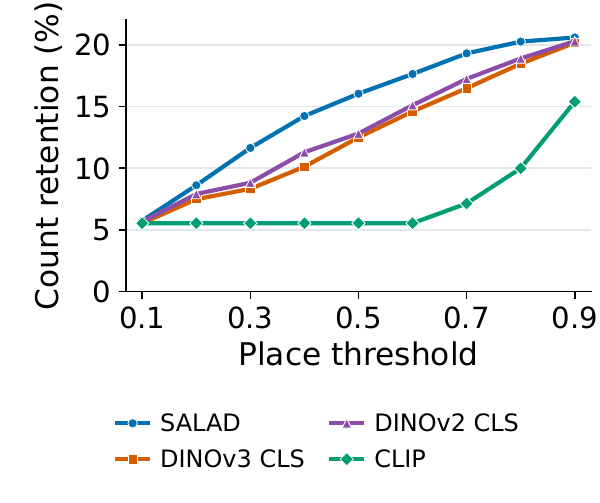}
        \caption{Object retention}
        \label{fig:place-object-retention}
    \end{subfigure}
    \caption{\textbf{Place encoder and threshold selection} on the
    validation split. (a) Localization error of held-out frames on frozen maps.
    (b) Ratio of object entries at $\varepsilon_o{=}0.6$ versus $0.8$, with the
    place partition fixed.}
    \label{fig:place-localization-retention}
\end{figure}

\subsection{Ablations}
\label{sec:exp-ablation}
We ablate the key design elements of \DejaVenu: the visit history, object
consolidation, feature-based place assignment, and the choice of place encoder.
The first 3 are evaluated on the test split with the hyperparameters
fixed; the encoder and thresholds are selected on the validation split.

\noindent\textbf{Visit history makes change trackable.}
Without the visit history, \DejaVenu still detects present objects (87.24 B-F1)
but scores 0 on C, exactly like the topological baselines, and Macro-F1 drops
by 18.9 points (\cref{tab:memory-update-ablation}). Replacing visit gating with
time decay recovers part of C (44.85) but lowers B-F1 from 86.46 to 66.01:
objects in places the robot has not recently revisited are forgotten even though
they are still there. Recording a miss only when the robot is back in a
recognized place gives the best result on both classes. 

\noindent\textbf{Consolidation keeps memory compact and object states clean.}
Storing every sighting as its own object entry multiplies total object entry size by 4.3 and lowers Macro-F1 by 14.6 points
(\cref{tab:consolidation-pose-ablation}), because repeated views of one object
split its visit history across duplicate entries. Merging only at the end of a
visit reduces memory to 8.30k entries and gives slightly higher retrieval
accuracy, but Macro-F1 remains below the full model. 

\noindent\textbf{Feature-based places match ground-truth geometry.}
We replace visual place assignment with cells defined by ground-truth poses at
three tolerances (\cref{tab:consolidation-pose-ablation}). Without any explicit
geometry, \DejaVenu performs on par with these oracle partitions: its Macro-F1
(74.06) is the highest of all four settings, and its retrieval and C-F1 fall
within the range spanned by the ground-truth variants (Top-1 70.20--76.77,
C-F1 56.00--66.67). This suggests that place features, without explicit geometry, capture the spatial partition reliably, which further supports metric-free design as a choice for robot spatial memory.

\noindent\textbf{Place encoder and thresholds.}
On the validation split, we sweep $\varepsilon_p$ for
SALAD~\cite{Izquierdo_CVPR_2024_SALAD}, DINOv2~\cite{oquab2023dinov2},
DINOv3~\cite{simeoni2025dinov3}, and CLIP~\cite{radford2021clip}
(\cref{fig:place-localization-retention}). We measure the localization error of
held-out frames on frozen maps and object retention, the ratio of object entries
at $\varepsilon_o$ of 0.6 versus 0.8. SALAD reaches low error at lower
thresholds and keeps the most entries stable, so we use it with
$\varepsilon_p{=}0.7$, where its error levels off, and $\varepsilon_o{=}0.8$.

\subsection{Drop-in Memory for Embodied MLLM Agent}
\label{sec:exp-static}

\begin{table}[!t]
    \centering
    \caption{\textbf{GOAT-Bench Val Unseen (\%).} $\dagger$: memory built
    from ground-truth depth and pose. \DejaVenu builds memory from RGB only; the
    downstream navigator uses depth and pose for all methods. Baseline results
    are from 3D-Mem~\cite{yang2024snapmem}.}
    \label{tab:goat-bench-dejaview}
    \resizebox{\linewidth}{!}{
    \begin{tabular}{lllcc}
        \toprule
        \textbf{} & \textbf{Method} & \textbf{Memory Input} & \textbf{Success Rate $\uparrow$} & \textbf{SPL $\uparrow$} \\
        \midrule
        & \textbf{\textit{Open-Sourced VLM Exploration}} \\
        & 3D-Mem w/o memory$^{\dagger}$ & RGB-D + pose & 40.6 & 14.6 \\
        & 3D-Mem$^{\dagger}$ & RGB-D + pose & 49.6 & 29.4 \\
        \midrule
        & \textbf{\textit{GPT-4o Exploration}} \\
        & Explore-EQA$^{\dagger}$ & RGB-D + pose & 55.0 & 37.9 \\
        & CG w/ Frontier Snapshots$^{\dagger}$ & RGB-D + pose & 61.5 & 45.3 \\
        & 3D-Mem w/o memory$^{\dagger}$ & RGB-D + pose & 58.6 & 38.5 \\
        & 3D-Mem$^{\dagger}$ & RGB-D + pose & \textbf{69.1} & 48.9 \\
        \rowcolor{resultgray} & DejaVenu (Ours) & RGB only & \textbf{69.1} & \textbf{49.5} \\
        \bottomrule
    \end{tabular}
    }
    \vspace{-10pt}
\end{table}

Beyond our own benchmark, we evaluate \DejaVenu on the public
GOAT-Bench~\cite{khanna2024goat}, where it serves as the scene memory of an
MLLM agent. We follow the protocol of
3D-Mem~\cite{yang2024snapmem} on Val Unseen, with 278 subtasks and memory
retained across sequential goals, and replace only the memory. 3D-Mem builds
its scene memory from ground-truth depth and pose, whereas \DejaVenu builds and
queries it from RGB alone; downstream TSDF navigation uses depth and pose for
all methods. With GPT-4o as the planner, \DejaVenu matches 3D-Mem in success rate and slightly exceeds it in SPL (49.5 vs. 48.9)
(\cref{tab:goat-bench-dejaview}). This demonstrates that \DejaVenu can work as a drop-in memory for a modern MLLM.
It also supports the point that increasingly strong perception and reasoning models make it possible to build an effective memory without precise geometry estimation.

\subsection{Real-Robot Navigation}
\label{sec:exp-robot}

\begin{figure}[!t]
    \centering
    \includegraphics[width=0.90\columnwidth]{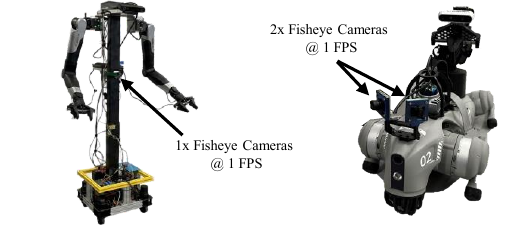}
    \caption{\textbf{Robot platforms.} YOR (left) runs NoMaD; Go2
    (right) runs MASt3R-Nav and LightNav-0.}
    \label{fig:evaluation-robots}
\end{figure}

\begin{table}[!t]
    \centering
    \caption{\textbf{Real-robot navigation with and without \DejaVenu
    graph planning.} SR: successes over trials. Err.: final distance to
    the goal. SPL: success weighted by path length. Len.: route length averaged over the four loop-closed routes, taught for the policy alone and planned with \DejaVenu.}
    \label{tab:goal_selection}
    \footnotesize
    \setlength{\tabcolsep}{3pt}
    \begin{tabularx}{\linewidth}{@{}l*{4}{>{\centering\arraybackslash}X}@{}}
        \toprule
        \textit{Turn robustness} & Err.\,(m)$\downarrow$ & SR$\uparrow$ $\approx45^\circ$ &
        \multicolumn{2}{c}{SR$\uparrow$ $>90^\circ$} \\
        \midrule
        NoMaD~\cite{sridhar2024nomad} & 0.93 & 6/10 & \multicolumn{2}{c}{0/10} \\
        \rowcolor{resultgray}
        + \DejaVenu & \textbf{0.55} & \textbf{7/10} & \multicolumn{2}{c}{\textbf{7/10}} \\
        \midrule
        \textit{Map topology} & Linear & \multicolumn{3}{c}{Loop-closed} \\
        \cmidrule(lr){2-2}\cmidrule(l){3-5}
         & SR$\uparrow$ & SR$\uparrow$ & SPL$\uparrow$ & Len.\,(m)$\downarrow$ \\
        \midrule
        MASt3R-Nav~\cite{garg2026mast3r} & 2/4 & 0/4 & 0.00 & 27.1 \\
        \rowcolor{resultgray}
        + \DejaVenu & 2/4 & \textbf{4/4} & \textbf{0.91} & \textbf{18.7} \\
        LightNav-0~\cite{wang2026lightnav} & 4/4 & 3/4 & 0.44 & 27.1 \\
        \rowcolor{resultgray}
        + \DejaVenu & 4/4 & 3/4 & \textbf{0.68} & \textbf{18.7} \\
        \bottomrule
    \end{tabularx}
    \vspace{-10pt}
\end{table}

\begin{figure}[!t]
    \centering
    \includegraphics[width=1.0\columnwidth]{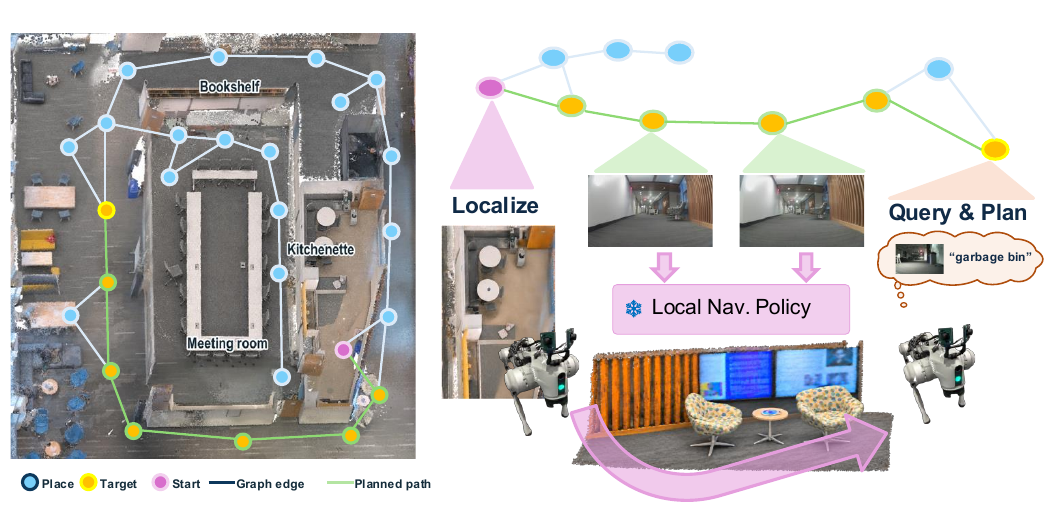}
    \caption{\textbf{Visual-waypoint navigation.} The robot localizes,
    plans a path to the queried target over the graph, and follows its keyframes
    with a local policy.}
    \label{fig:navigation-pipeline}
    \vspace{-8pt}
\end{figure}

We plug \DejaVenu into three popular visual navigation policies covering different domains:
NoMaD~\cite{sridhar2024nomad}, a classical image-goal
policy; MASt3R-Nav~\cite{garg2026mast3r}, a recent image-goal navigator that
takes geometry from 3D reconstruction as input; and
LightNav-0~\cite{wang2026lightnav}, a 4B vision-and-language navigation model. 
NoMaD runs on the wheeled YOR robot,
and the other two run on a Unitree Go2 (\cref{fig:evaluation-robots}). In each
scene, the robot is first driven around to get a teaching traversal. Without
\DejaVenu, a policy follows this traversal as its route, as in the protocol of
MASt3R-Nav; with \DejaVenu, the same traversal gets built into the graph, and the policy
follows the planned path instead (\cref{fig:navigation-pipeline}). 
Results are in~\cref{tab:goal_selection}.

\noindent\textbf{\DejaVenu keeps the policy on track through sharp turns.}
NoMaD, the weakest of the three policies, struggles with longer routes, so it is tested on shorter routes that
isolate turning. Its native relocalization can lock onto an earlier waypoint
after a sharp turn and fails all 10 trials on turns greater than $90^\circ$.
Following \DejaVenu's planned place sequence raises success to 7/10 and reduces
distance error.

\noindent\textbf{\DejaVenu finds shorter routes through loop closures.}
For MASt3R-Nav and LightNav-0, we group routes by the topology of the map built
from the teaching traversal. In a \emph{linear} map, the graph is a chain and
the planned path is the taught route itself. Here graph planning leaves success
unchanged, and MASt3R-Nav fails on half of the routes, which reflects its
difficulty with long trajectories. In a \emph{loop-closed} map, loop closures
on graph helps plan a shorter and more efficient route, which massively
increases success for Mast3R-Nav and raises SPL for LightNav-0. 

\section{Limitations}
\label{sec:limitations}
The visit history treats a missed detection during a recognized revisit as
evidence of absence, so an occluded, out-of-view, or undetected object can be
reported as removed, and the binary history is not a calibrated model of object
state. \DejaVenu also inherits failures of its segmentation, vision-language,
and place recognition models, such as duplicated objects, merged instances, or
false loop closures, and contextual queries resolve relations only at the
granularity of a place cell. Finally, a topological graph does not replace
metric geometry for collision avoidance, manipulation, or fine spatial
relations. We see these limitations as reasons to combine \DejaVenu with
geometry, not as reasons to discard either. Local metric estimates could be
attached to individual place cells, and visibility cues could be used to
separate occlusion from removal.

\section{Conclusion}
\label{sec:conclusion}
Long-term spatial memory does not require precise global geometry. \DejaVenu
organizes RGB experience into a feature-space graph of place cells that is
updated locally as scenes change. It outperforms geometric and topological
memories under change, matches ground-truth-geometry memory on GOAT-Bench, and
improves real-robot navigation. \ifarxiv We have released \DejaZoo to benchmark robot spatial memory in
changing environments.
\else We will release \DejaZoo to
benchmark robot spatial memory in changing environments.\fi

\section*{Acknowledgements}
We thank Shibo Zhao, Sihang Li, and Zhaojing Yang for helpful discussions, and Zeyu Jiang and Charles Meier-Vargas for their help with early data collection and hardware. The work was supported in part through NSF grants 2238968 and 2514030, and by NYU IT High
Performance Computing resources, services, and staff expertise. This research
was also supported by the NVIDIA RTX 6000 Ada GPUs awarded to the AI4CE lab via
the NVIDIA Academic Grant Program.

{
    \small
    \bibliographystyle{ieeenat_fullname}
    \bibliography{main}
}
\clearpage
\appendix

\section{\DejaZoo Details}
\label{sec:supp-dejazoo}

\noindent\textbf{Capture.}
Each scene is captured with a MetaCam Air scanner, which carries
factory-calibrated LiDAR and two fisheye cameras. The
scanner's LiDAR-inertial-visual pipeline produces camera poses and a dense 3D
map of each scene~\cite{liu2025wanderland}. \DejaVenu and the RGB-only
baselines receive only the fisheye RGB images; poses and maps are used only as
evaluation ground truth and, for LIV-SLAM Semantic Map, as its input.

\noindent\textbf{Scripted changes.}
Every test scene is traversed three times, and each validation scene two or three times. Before each traversal, the object
arrangement is generated by a randomization script that assigns objects to
locations or removes them, and guarantees that every scene contains all three kinds of change
across its traversals: additions, removals, and relocations. Objects are then
placed by hand according to the generated arrangement.

\noindent\textbf{Annotation.}
Annotators label every object directly in the captured images, marking the
frames in which each object is visible (\cref{fig:supp-annotation}). This yields around 8,000 annotations
over more than 50 unique objects. Traversal boundaries are recorded with the
annotations and are used only for evaluation, except for the two methods that
receive them by protocol (\cref{sec:supp-baselines}).

\noindent\textbf{Traversals and labels.}
Each method processes the three traversals of a scene as one continuous
stream. The end of each traversal defines a snapshot at which the memory is
queried. At a snapshot,
the ground-truth state of a queried object is
\textbf{B} (present) if it is annotated in the latest traversal,
\textbf{C} (removed) if it was annotated in an earlier traversal but not in the
latest one, and
\textbf{A} (never observed) if it has not been observed and annotated up to that
snapshot.
Retrieval queries are the \textbf{B} cases. A returned frame is counted as
correct only if it is one of the frames annotated with the queried object in
the latest traversal, \ie, it shows the object at its latest location.

\begin{figure*}[t]
    \centering
    \includegraphics[width=0.82\textwidth]{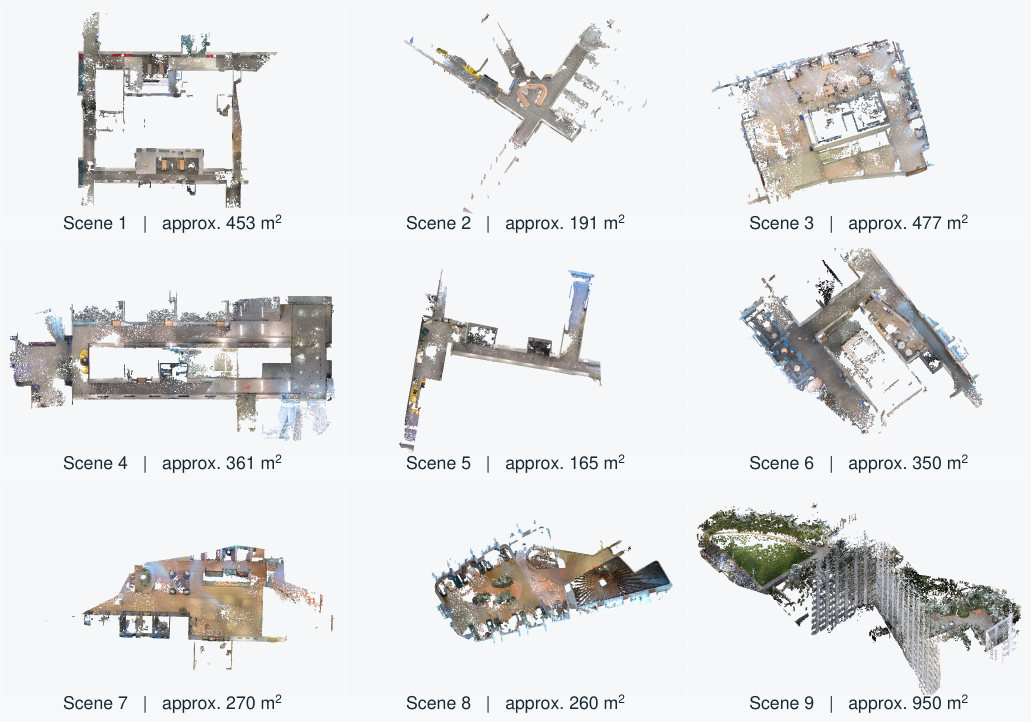}
    \caption{\textbf{\DejaZoo test scenes.} Ground-truth point clouds of the
    nine test scenes with their scanned areas, 3{,}477\,m$^2$ in total. Scenes
    1--8 are indoor and Scene~9 is outdoor. Each scene is traversed three times.}
    \label{fig:supp-scenes}
\end{figure*}

\begin{figure*}[t]
    \centering
    \includegraphics[width=0.66\textwidth]{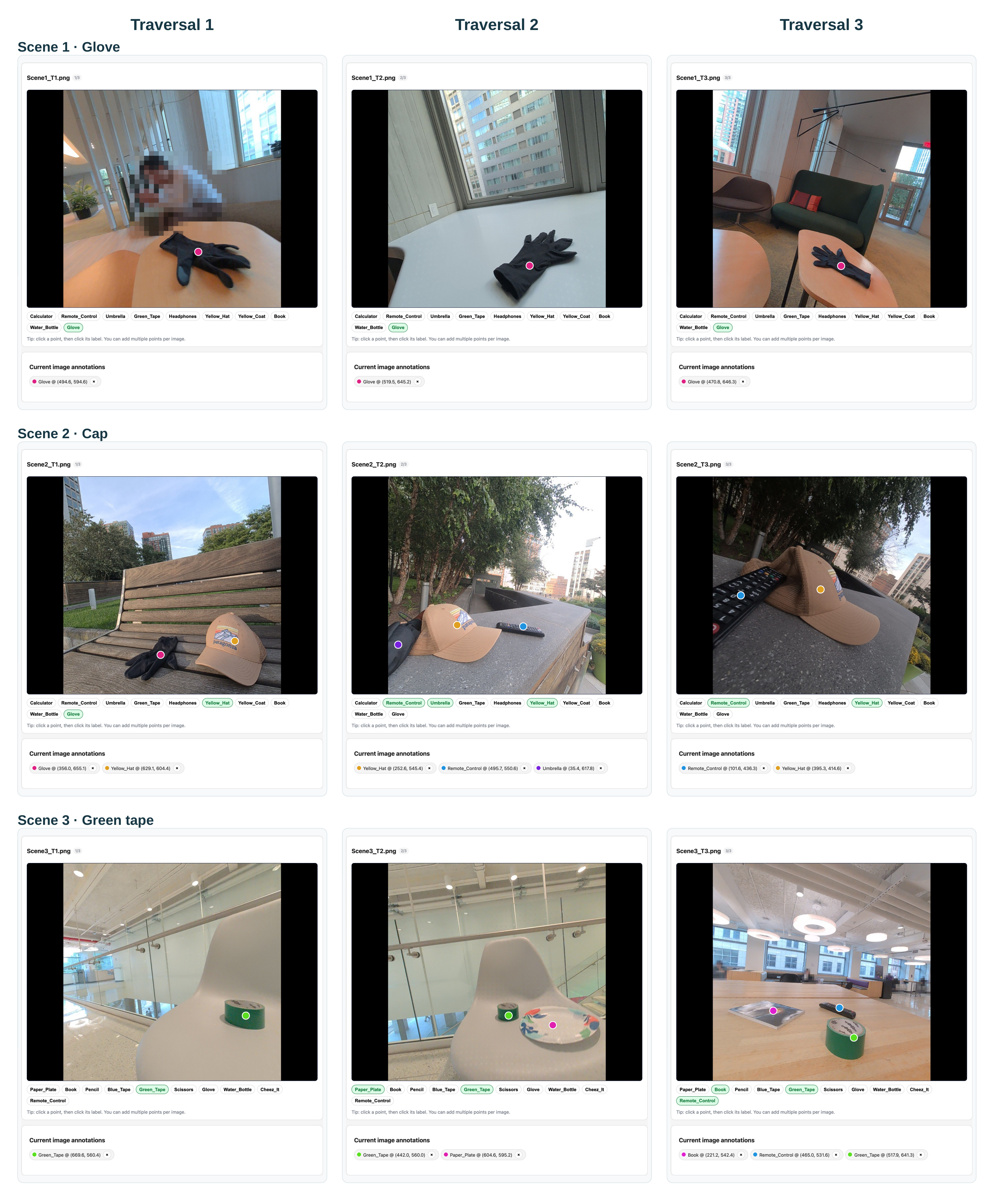}
    \caption{\textbf{Annotation examples.} Each row follows one object through
    the three traversals of a scene as it is relocated. Annotators click on each
    visible object and assign it a label from the scene's object list (label
    bar), producing the colored points and the per-image annotation list below
    each frame. Passersby are mosaicked. Scene indices in this figure number the
    three examples and differ from those in \cref{fig:supp-scenes}.}
    \label{fig:supp-annotation}
\end{figure*}

\noindent\textbf{Splits.}
Three scenes form the validation split and are used only to select
hyperparameters. The remaining nine scenes form the test split, on which all
results and ablations in the main text are reported. The test split contains
198 retrieval queries and 270 state queries (32 A, 198 B, 40 C).
\cref{fig:supp-scenes} shows the nine test scenes.

\noindent\textbf{Release and privacy.}
\DejaZoo, including images, scanner poses and maps, annotations, and
evaluation ground truth, is available at
\url{https://huggingface.co/datasets/juexzz/DejaZoo} under CC BY-NC 4.0; code is at
\url{https://github.com/ai4ce/DejaVenu}. People who appear
incidentally in the images are not subjects of the data collection, and identified faces and privacy-sensitive screen content are mosaicked in the released data.

\section{Implementation Details}
\label{sec:supp-impl}

\noindent\textbf{Perception front end.}
All methods, including \DejaVenu, use the same cached object observations.
Objects are segmented with the automatic mask generator of SAM~2.1 with the
Hiera-B+ backbone~\cite{ravi2024sam}, using 24 points per side, a predicted-IoU
threshold of 0.92, a stability-score threshold of 0.95, and a minimum mask
area of 100 pixels. Each mask's bounding box is padded by 20\% on each side,
and the crop is encoded with SigLIP so400m-patch14-384~\cite{zhai2023sigmoid}
into a 1152-dimensional, $\ell_2$-normalized embedding.

\noindent\textbf{Text queries.}
A query is formatted as ``a photo of a \{query\}'', padded to 64 tokens, and
encoded with the SigLIP text encoder. All scores are cosine similarities
between normalized embeddings. The state threshold $\tau{=}0.14$ is shared by
all methods.

\noindent\textbf{Place embeddings.}
By default, place embeddings use DINOv2-SALAD~\cite{Izquierdo_CVPR_2024_SALAD}; the encoder choice is discussed in \cref{sec:exp-ablation}. With
multiple cameras, the per-camera descriptors of a synchronized observation are
concatenated, so no extrinsic calibration between cameras is required. By
default, $\varepsilon_p{=}0.7$ and $\varepsilon_o{=}0.8$.

\noindent\textbf{Retrieval and readout.}
For the frame retrieval, Top-2 Recent returns the more
recent of the latest sightings of the two highest-ranked entries and breaks
timestamp ties by score. 
For the state readout, $\tau$ is applied to the
highest score over all entries, including those whose latest visit bit is 0.
In practice, open visits are closed on a copy of the graph before readout. 
For the contextual queries, the ten highest-scoring entries are reranked using the contextual scores.

\begin{figure}[h]
    \centering
    \includegraphics[width=\linewidth]{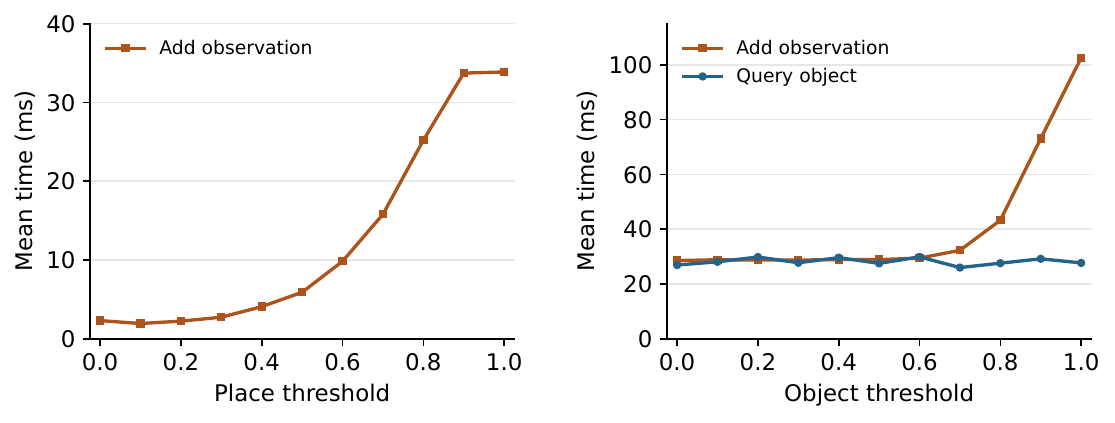}
    \caption{\textbf{Memory operation time} per synchronized image pair
    (add) and per encoded query (query) on the validation scenes, excluding
    feature extraction.}
    \label{fig:memory-runtime}
\end{figure}

\noindent\textbf{Memory operation time.}
\cref{fig:memory-runtime} reports memory operation time on the validation
scenes. \emph{Add} processes one new observation: it is assigned
to an existing or new place, and its object observations are incorporated.
\emph{Query} covers candidate scoring and selection for an already encoded
query. Feature extraction is excluded. Querying takes about 26--30\,ms across the
threshold sweep, and insertion time grows with the thresholds because higher
thresholds keep more cells and entries.

\section{Baseline Details}
\label{sec:supp-baselines}
None of the baselines was designed to classify objects as never observed,
present, or removed. We therefore equip each with the most faithful readout its
map supports, without adding a new disappearance detector beyond what is
described below. Unless stated otherwise, all methods process each scene as one
continuous stream.

\noindent\textbf{Dense metric maps.}
VGGT-SLAM~2.0~\cite{maggio2026vggtslam2}, LoGeR~\cite{zhang2026loger},
LingBot-Map~\cite{chen2026lingbot}, ABot-Recon~\cite{han2026abot}, and
DepthAnything3~\cite{lin2025depth} provide RGB-only reconstructions; for
DepthAnything3, we use the streaming variant from its official repository to
handle long sequences. LIV-SLAM Semantic Map
uses the scanner's LiDAR-inertial-visual point cloud directly. Following
DynaMem~\cite{liu2025dynamem}, each reconstruction is lifted to semantic voxels
by projecting the shared object embeddings into 3D. Each voxel keeps the frames
that contributed to it, so a retrieved voxel returns a source frame.

\noindent\textbf{Visibility carving and history.}
An existing voxel is carved when a later observation sees past it: with
projected voxel depth $z$ and a valid new depth $d$, it is carved if
$d > z + s$, where $s$ is the voxel size. Occluded, out-of-view, and missing
depth leave the voxel untouched. Carved semantic evidence is kept separately as
history, and a re-observation starts a fresh current-state accumulator instead
of reviving the old one. Frame retrieval uses current voxels only. For the
state readout, a query scoring below $\tau$ on all current and historical
evidence is \textbf{A}; otherwise it is \textbf{B} if current evidence reaches
$\tau$ and \textbf{C} if only historical evidence does.

\noindent\textbf{LT-Mem.}
The released LT-Mem~\cite{lee2026ltmem} originally uses a MASt3R-SLAM backend.
In practice, LingBot-Map produced better reconstructions on \DejaZoo, consistent
with its stronger results on public 3D reconstruction
benchmarks~\cite{chen2026lingbot}, so we replace MASt3R-SLAM with LingBot-Map as
the backend.
Following LT-Mem's multi-session protocol, we provide ground-truth traversal
boundaries, reconstruct each traversal independently, and align the maps with
MR.ScaleMaster. LT-Mem uses its own multi-session update instead of visibility
carving, and its state readout takes the maximum similarity over its active and
historical evidence. Apart from LIV-SLAM Semantic Map, which inherits traversal
boundaries from the scanner reconstruction, no other method receives them.

\noindent\textbf{ConceptGraphs and HOV-SG.}
We keep the native object identities, descriptors, fusion, and query ranking of
ConceptGraphs~\cite{gu2023conceptgraphs} and HOV-SG~\cite{werby2024hovsg}, and
add an offline state overlay. Each object's point support is discretized at the
method's native voxel size (2.5\,cm for ConceptGraphs, 2\,cm for HOV-SG), and
support points are carved with the rule above using only frames after the
object's latest contributing frame. An object becomes history-only when all of
its support is carved; if any support survives, it remains current. The state
readout then follows the dense maps. 

\noindent\textbf{RoboHop.}
RoboHop~\cite{garg2024robohop} has no removal mechanism. Its readout predicts
\textbf{A} if the best score is below $\tau$ and \textbf{B} otherwise, so it
never predicts \textbf{C}.

\noindent\textbf{SuperMap.}
SuperMap~\cite{zhao2026supermap} uses its native object lifecycle. To avoid missing any annotated frame, we disable its original
periodic subsampling and static- and yaw-based frame filtering.
An object is scored by the highest query similarity
among its member observations, and the corresponding observation is returned
as the retrieved frame. For the state readout, active evidence reaching $\tau$
gives \textbf{B}, archived evidence reaching $\tau$ gives \textbf{C}, and
\textbf{A} otherwise. Because the native lifecycle archives an object only after
repeated disappearance votes, removed objects in our streams remain active. We believe the behavior could change with different data streams though we did not re-collect the benchmark for SuperMap.

\section{Additional Results}
\label{sec:supp-results}

\noindent\textbf{Full ablation results.}
\cref{tab:supp-ablation} extends \cref{tab:consolidation-pose-ablation} with per-class F1.
Removing consolidation lowers all three classes, since repeated views split one
object across duplicate entries. Without using any pose, \DejaVenu's feature-based place
assignment matches or exceeds ground-truth pose cells in Macro-F1 (74.06 versus
71.03--72.77). Coarser pose cells trade A-F1 (from 72.46 to 65.85) for higher
C-F1 and retrieval accuracy.

\begin{table}[h]
\centering
\footnotesize
\caption{\textbf{Consolidation and place assignment} on the \DejaZoo test split,
with all state classes (\%).}
\label{tab:supp-ablation}
\setlength{\tabcolsep}{3pt}
\begin{tabular}{lccccccc}
\toprule
 & \multicolumn{2}{c}{Retrieval} & \multicolumn{4}{c}{Object state F1} \\
\cmidrule(lr){2-3}\cmidrule(l){4-7}
Variant & Top-1 & Top-2 & A & B & C & Macro \\
\midrule
Full \DejaVenu & 70.71 & 81.82 & 78.26 & 86.46 & 57.47 & 74.06 \\
No consolidation & 65.66 & 76.77 & 64.29 & 72.99 & 41.18 & 59.48 \\
Visit-end only & 67.17 & 83.84 & 68.97 & 83.07 & 53.85 & 68.63 \\
\midrule
GT pose, 0.5\,m \& $45^\circ$ & 70.20 & 81.31 & 72.46 & 84.64 & 56.00 & 71.03 \\
GT pose, 1\,m \& $45^\circ$ & 73.23 & 81.82 & 67.53 & 84.07 & 60.61 & 70.73 \\
GT pose, 2\,m \& $90^\circ$ & 76.77 & 86.36 & 65.85 & 85.79 & 66.67 & 72.77 \\
\bottomrule
\end{tabular}
\end{table}

\begin{figure}[h]
    \centering
    \includegraphics[width=\linewidth]{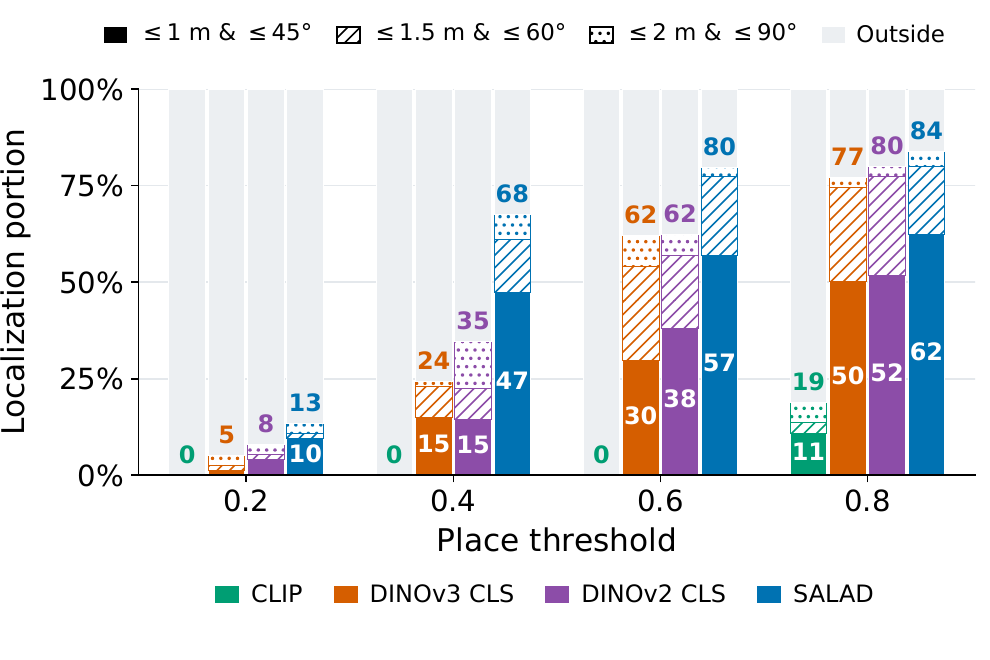}
    \caption{\textbf{Visual place cells are largely spatially coherent.} Share of
    held-out frames localized within three nested translation and rotation
    tolerances (solid, striped, dotted); gray marks frames outside the widest
    tolerance. Metric poses are used only for evaluation. Averaged over the
    three validation scenes.}
    \label{fig:place-separation}
\end{figure}

\noindent\textbf{Spatial coherence of place cells.}
This experiment tests whether place cells built only from feature similarity
also correspond to compact regions of physical space. On each validation scene,
we hold out a subset of frames, build the graph from the remaining frames, and
localize each held-out frame to the frozen graph by place-embedding matching.
Using ground-truth poses, we then count a held-out frame as localized within a
tolerance if its matched place cell lies within that translation and rotation
distance. \cref{fig:place-separation} reports these ratios under three nested
tolerances, for four place encoders and a range of place thresholds
$\varepsilon_p$. A larger share within tight tolerances means that the encoder
separates space more finely. Raising $\varepsilon_p$ moves more held-out frames
into tighter tolerances, and SALAD gives the largest well-localized share over
the intermediate threshold range. Place cells are not meant to be metrically
precise: at these thresholds, most held-out frames with SALAD are localized to
a cell within 1--2\,m, which is sufficient for navigation.

\section{Real-Robot Deployment Details}
\label{sec:supp-robot}

\noindent\textbf{Platforms, sensing, and execution.}
NoMaD~\cite{sridhar2024nomad} runs entirely onboard the wheeled YOR
robot~\cite{yor} with one front fisheye camera at 1\,FPS.
MASt3R-Nav~\cite{garg2026mast3r} and LightNav-0~\cite{wang2026lightnav} run on
a Unitree Go2 with an NVIDIA Jetson Orin~NX, two side fisheye cameras at
1\,FPS for \DejaVenu memory, and the built-in front RGB camera for navigation.
Timestamp matching within 50\,ms pairs side-camera sightings with front frames
without extrinsic calibration. Because memory extraction, MASt3R-Nav, and 4B
LightNav-0 exceed the compute of the Jetson Orin~NX, heavy visual inference runs
asynchronously on a remote RTX~6000~Ada or RTX~5090 workstation over a Wi-Fi
relay. Meanwhile, the Jetson Orin~NX runs sensing, local tracking, wired
Ethernet control via ROS~2 and Unitree SDK2, and safety stops on stale inputs or
operator override.

\noindent\textbf{Policy integration.}
\DejaVenu connects to all three policies without modifying their weights.
\emph{NoMaD} follows planned place keyframes with one-node look-ahead, replacing
its native $\pm 2$-node cyclic localization.
\emph{MASt3R-Nav} keeps the destination image fixed while \DejaVenu restricts
geometric matching and planning to the planned route, adding pairwise geometric
links across loop-closure visits in a route-specific map copy.
For \emph{LightNav-0}, a VLM converts the ordered route keyframes into a
language instruction once per mission; an onboard MPC on the Jetson Orin~NX
tracks the predicted trajectories, with Go2's built-in obstacle avoidance
enabled.

\noindent\textbf{Evaluation protocol and SPL.}
Paired Go2 trials in \cref{sec:exp-robot} share the same teaching recording,
visually confirmed start, and destination image, varying only \DejaVenu graph
routing. In \cref{tab:goal_selection}, the reported taught and shortcut lengths come from
planar odometry between matching start and goal areas, averaged over the four
routes and shared across both Go2 policies. For SPL, a successful
trial contributes $\ell_i / \max(\ell_i, p_i)$, where $\ell_i$ is the reference
distance and $p_i$ is the executed odometry distance, and a failed trial
contributes zero.

\end{document}